\pdfoutput=1
\PassOptionsToPackage{table}{xcolor}
\documentclass{article}
\usepackage{iclr2027_conference,times}

\IfFileExists{math_commands.tex}{%%%%% NEW MATH DEFINITIONS %%%%%

\usepackage{amsmath,amsfonts,bm}

\def\eqref#1{equation~\ref{#1}}
\def\1{\bm{1}}

\DeclareMathAlphabet{\mathsfit}{\encodingdefault}{\sfdefault}{m}{sl}
\SetMathAlphabet{\mathsfit}{bold}{\encodingdefault}{\sfdefault}{bx}{n}

}{}

\usepackage{latexsym}
\usepackage{amsmath}
\usepackage{amssymb}
\usepackage{bbm}
\usepackage{booktabs}
\usepackage{multirow}
\usepackage{graphicx}

\newcommand{\safeincludegraphics}[2][]{%
 \IfFileExists{#2}{\includegraphics[#1]{#2}}{%
 \begingroup
 \setlength{\fboxsep}{0pt}%
 \fbox{\parbox[c][0.22\textheight][c]{0.96\linewidth}{%
 \centering\small Missing figure asset:\\[3pt]\texttt{\detokenize{#2}}}}%
 \endgroup}}
\usepackage{subcaption}
\usepackage[table]{xcolor}
\usepackage{microtype}
\usepackage{inconsolata}
\usepackage[most]{tcolorbox}
\tcbuselibrary{breakable}
\usepackage{hyperref}
\usepackage{url}

\definecolor{accbg}{HTML}{F2F6FF}

\tcbset{
 promptbox/.style={
 enhanced,
 breakable,
 colback=gray!5,
 colframe=black!60,
 fonttitle=\bfseries,
 boxrule=0.5pt,
 left=6pt, right=6pt, top=6pt, bottom=6pt,
 }
}

\newcommand{\pvar}[1]{\textcolor{blue}{\texttt{\{#1\}}}}

\title{Let the Weak Judge:\\ Annotation-Free Process Rewards
 \\ for Multimodal E-commerce Relevance}

\author{Hongjie Zheng$^{1}$, Jiahao Chao$^{2}$, Zhiqiang Liu$^{2}$, Yan Shao$^{2}$, \\ \textbf{Jilong Wang$^{2}$, Shi Qiu$^{2}$, Yang Luo$^{2}$, Ping Yi$^{1}$} \\ $^{1}$Shanghai Jiao Tong University \quad $^{2}$Xiaohongshu}

\iclrfinalcopy
\begin{document}
\maketitle

\begin{abstract}
Outcome-only reinforcement learning can improve final-label accuracy without
making discriminative multimodal reasoning evidence-grounded. In tasks with a
small label space, GRPO can exploit lexical shortcuts and fabricate
\textit{forced associations}: rhetorically plausible links that reach a target
label without a supporting cross-modal evidence chain. Process reward models
(PRMs) address this problem in principle, but usually require costly step-level
annotations and can mis-score policy traces outside their training distribution.
We propose \textbf{WISE-GRPO}, an annotation-free process reward based on
\textit{evidence recoverability}. At each intermediate step, we mask the
policy's upfront answer and ask an independent weak-model committee to continue
from the reasoning prefix. The prefix is rewarded only when the evidence it
contains lets the committee recover the ground-truth label. An answer-first
policy and a think-first evaluator prevent answer leakage, while progressive
weights emphasize the integrative decisions near the end of the task template.
Across four e-commerce benchmarks and two multimodal backbones, WISE-GRPO
achieves the best accuracy among the evaluated methods in all eight settings,
improving over outcome-only GRPO by $+1.5$ to $+4.8$ accuracy points. Analyses
show that the reward tracks evidence rather than surface form and reduces
forced-association behavior, without step-level human annotation.
\end{abstract}

\section{Introduction}
\label{sec:intro}

Outcome-only reinforcement learning does not require evidence-grounded
reasoning. When GRPO~\citep{shao2024deepseekmathpushinglimitsmathematical}
optimizes a multimodal policy against a sparse label reward on discriminative
tasks with a small label space, a policy can reach the correct class by exploiting
lexical shortcuts rather than resolving the relevant cross-modal evidence. More
problematically, it can fabricate \textit{forced associations}: hedging rhetoric
that bridges an unsupported logical gap to the target label. Across the four
e-commerce benchmarks studied here, up to $64.3\%$ of late-training
outcome-reward-only responses contain such rhetoric.

This failure exposes a gap between label correctness and evidence
communicability. A reasoning trace should not receive credit merely because it
looks coherent or happens to end in the correct label. It should receive credit
when the evidence accumulated so far is sufficient for an independent reader to
make the correct decision. Existing process reward models (PRMs) approach this
goal by scoring individual steps~\citep{lightman2023letsverifystep}, but
step-level human labels for query--product reasoning are expensive and quickly
become stale as catalog attributes and business rules evolve~\citep{khalifa2025processrewardmodelsthink,chen2026vrprmprocessrewardmodeling}.
A static learned PRM can also reward fluent but evidence-lacking traces after
the policy shifts away from its training distribution
~\citep{zhang2025lessonsdevelopingprocessreward}.

We therefore ask a different question: \emph{does a reasoning prefix make the
correct label recoverable?} A prefix that organizes the necessary cross-modal
evidence should enable a reader without access to the policy's decision to
recover the ground-truth label. This operationalizes process supervision as a
verifiable prefix-continuation test: a prefix receives credit only when it
enables an independent evaluator to recover the label.

We instantiate this principle with \textbf{WISE-GRPO} (\textbf{W}eak-model
\textbf{I}nformed \textbf{S}tep-wise \textbf{E}valuation GRPO). The policy
outputs an answer-first trace; at every intermediate prefix, its answer is
masked and a committee of evidence-sensitive weak evaluators independently
continues the reasoning in a think-first format. The process reward is the
committee's recovery accuracy on the ground-truth label. The asymmetric formats
prevent answer leakage. Easy-data training and committee construction provide
evaluators with headroom while preserving sensitivity to prefix evidence, and
progressive step weights emphasize the later integrative decisions of the fixed
reasoning template.

\textbf{Our contributions.} First, we formulate annotation-free process
supervision as \emph{evidence recoverability}: a prefix is rewarded only when
it lets an independent evaluator recover the correct discrete label. Second, we
realize this criterion through an answer-masked asymmetric continuation protocol
and an evidence-sensitive weak-model committee, yielding WISE-GRPO. Third,
across four e-commerce benchmarks and two multimodal backbones, WISE-GRPO
improves accuracy over outcome-reward and supervised-PRM baselines. Controlled
probes further show that the recovery reward responds to evidence content rather
than surface form, while training reduces forced-association behavior.

\vspace{-2mm}
\section{Related Work}
\label{sec:related}

\paragraph{Process Rewards for LLM RL.}
Outcome reward models (ORMs) provide sparse feedback that limits multi-step
credit assignment, motivating a line of work on dense
signals~\citep{lightman2023letsverifystep,wang2023mathshepherd}. Two threads are
particularly relevant. Step-level supervised PRMs collect per-step labels
either from humans or from Monte-Carlo rollouts, then train a scorer used as an
RL reward or a re-ranker~\citep{luo2024improvemathematicalreasoninglanguage}. This
line reaches strong results in math reasoning but inherits the cost and
coverage of step-level data. A second thread parameterizes the reward as
progress under a distinct evaluator policy, arguing that a step should be
credited when it changes the likelihood of eventual
success~\citep{setlur2024rewardingprogressscalingautomated}. Concurrent work also
shows that generative verifiers trained with next-token
prediction~\citep{zhang2025generativeverifiersreward} and implicit PRMs derived
from outcome-only data~\citep{yuan2024freeprocessrewards} can approach
supervised-PRM performance without dense annotation. Our answer-recovery test
sits in the same family of annotation-free Process Rewards, and instantiates it
for a setting these works do not address: discriminative multimodal
classification with a small label space, where the correctness signal is
categorical rather than a scalar success probability.

\begin{figure}[t]
 \centering
 \safeincludegraphics[width=\linewidth]{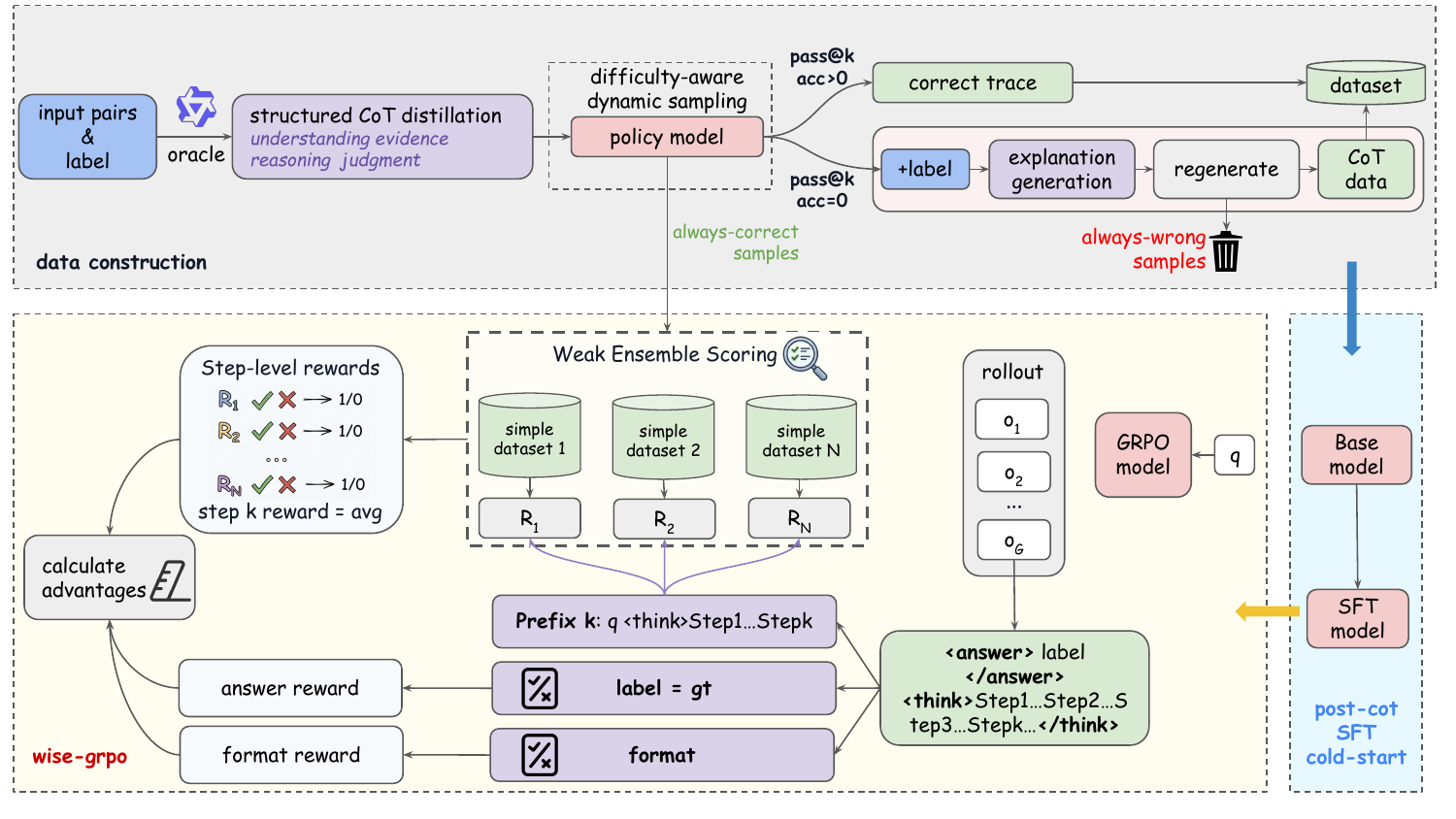}
 \caption{\textbf{Overview.} \textit{Top:} oracle-guided structured CoT
 distillation partitions data by pass@N difficulty; correct traces seed SFT,
 always-correct instances train the weak committee. \textit{Bottom:}
 WISE-GRPO rewards each step by how well a weak-model committee, given only
 the prefix, recovers the ground-truth label.}
 \label{fig:overall_framework}
\vspace{-6mm}
\end{figure}
\vspace{-2mm}
\paragraph{LLM-based e-commerce relevance.}
Query-product relevance has moved from lexical
matching~\citep{devlin2019bertpretrainingdeepbidirectional} to reasoning-driven
LLM pipelines. LREF combines SFT, CoT, and
DPO~\citep{Tang_2025,rafailov2024directpreferenceoptimizationlanguage}. TaoSR1
applies GRPO with difficulty-aware
sampling~\citep{dong2026taosr1thinkingmodelecommerce} but keeps outcome-only
rewards. TaoSR-SHE~\citep{jiao2026shestepwisehybridexamination} and
TaoSR-AGRL~\citep{yang2026taosragrladaptiveguidedreinforcement} introduce
step-level supervision, but both rely on hand-crafted criteria or a separately
trained PRM. WISE-GRPO differs in that step rewards are derived from the
answer-recovery behavior of a weak-model committee, requiring neither hand-designed
criteria nor step-level human labels.

\section{Evidence Recoverability as Process Supervision}
\label{sec:method}

\subsection{The Answer-Recovery Test}
\label{sec:architecture}

A reasoning prefix is worth crediting only if it lets an independent reader
reach the correct conclusion. We instantiate this criterion by extracting the
first $k$ steps of a policy trajectory, masking the policy's upfront answer,
and passing the prefix to a committee of weak models that must resume reasoning
and produce their own label. A step earns reward only when the committee
recovers the ground-truth label from the prefix alone. The subjective question
``is this step correct?'' is replaced by the verifiable question ``does this
prefix carry enough evidence for a capacity-limited reader to finish the
task?''.

\paragraph{Preventing answer leakage through asymmetric continuation.}
We deliberately place the policy and the committee on \emph{opposite} sides of
the answer-reasoning order. The policy generates in a \textbf{Post-CoT} form,
$\texttt{<answer>}\ y^{\star}\ \texttt{</answer>}\ \texttt{<think>}\ t\
\texttt{</think>}$: emitting the label first anchors the decision and prevents
mid-trace drift from corrupting the final prediction. The committee generates
in a \textbf{Pre-CoT} form, $\texttt{<think>}\ t\ \texttt{</think>}\
\texttt{<answer>}\ \hat{y}\ \texttt{</answer>}$: without access to the policy's
answer, each evaluator must produce its own reasoning from the truncated prefix
and commit to a label at the end. This asymmetry is what makes recovery
accuracy meaningful: the two agents optimize different objectives yet share a
label space, so the committee's label is an independent judgment of the
prefix's evidence content.

\subsection{Constructing an Evidence-Sensitive Evaluator Committee}
\label{sec:committee_construction}
For committee construction we collect the trivial-instance pool
$\mathcal{D}_{\text{easy}}$, partition it into $M$ disjoint subsets, and train
$M$ weak evaluators independently via SFT from the same base model as the policy.
Disjoint training subsets induce complementary errors across evaluators, which is what majority voting later exploits.
Training only on easy data also prevents the evaluators from acquiring the
policy's harder-case reasoning patterns; a committee that shares the policy's
biases would give free credit for structural familiarity rather than for
evidence.

\subsection{Aggregating Recovery across Reasoning Steps}
\label{sec:rl_training}

A recoverable prefix is useful only when the evaluator has enough headroom to
rely on the prefix rather than on its own priors. Section~\ref{sec:reward_analysis}
validates this condition empirically. During RL rollout we extract the reasoning trace $t$ from the policy's Post-CoT
output, parse it into $K$ steps $\{s_1,\dots,s_K\}$, and for each $k$ form a
Pre-CoT prefix $p_k=[x,\ \texttt{<think>},\ s_1,\dots,s_k]$ that is dispatched
to the committee. Each evaluator $\mathrm{RM}_j$ resumes reasoning from $p_k$
and produces a label $\hat{y}_{k,j}$. The step-level process reward is the
committee's empirical recovery accuracy,
\begin{equation}
 R_k(c) \;=\; \frac{1}{M}\sum_{j=1}^{M}
 \mathbf{1}\!\left[\hat{y}_{k,j}=y^{\star}\right].
\end{equation}
The total trajectory reward combines outcome, format, and progressive process
signals,
\begin{equation}
 R(c) \;=\; \lambda_{\text{acc}} R_{\text{acc}}
 \;+\;\lambda_{\text{fmt}} R_{\text{fmt}}
 \;+\;\lambda_{\text{proc}}\sum_{k=1}^{K}\alpha_k R_k(c),
\end{equation}
with $R_{\text{acc}}=\mathbf{1}[\hat{y}=y^{\star}]$, format reward
$R_{\text{fmt}}=\tfrac{1}{2}(R_{\text{tag}}+R_{\text{step}})$, and non-decreasing step coefficients $0<\alpha_1\le\dots\le\alpha_K$.
Rather than weighting all prefix-level rewards uniformly, we align their
contributions with the functional roles of the structured reasoning template.
Early steps identify the intent and extract local evidence, whereas later steps
consolidate evidence across modalities and apply the task-specific decision
rule that determines the label. We therefore use non-decreasing coefficients
$0<\alpha_1\le\dots\le\alpha_K$ to place more optimization mass on these
integrative decisions, rather than claiming that every recovery curve must be
strictly monotone. Table~\ref{tab:ablation_stepwise} validates this weighting
choice directly across all eight settings.

We optimize with GRPO. For a group of $G$ samples
$\{c_i\}_{i=1}^{G}\sim\pi_{\text{old}}(\cdot\mid x)$, the group-normalized
advantage $A_i=(R(c_i)-\mu_R)/\sigma_R$ and the clipped surrogate
$\mathcal{L}_{\text{GRPO}}=-\mathbb{E}[\min(\rho_iA_i,\ \mathrm{clip}(\rho_i,
1-\varepsilon,1+\varepsilon)A_i)]$, where
$\rho_i=\pi_{\theta}(c_i\mid x)/\pi_{\text{old}}(c_i\mid x)$.

\section{Why Answer Recovery Measures Evidence}
\label{sec:reward_analysis}
\vspace{-1mm}
The method rests on the hypothesis that a weak-model committee recovers the correct label from a prefix only when the prefix contains genuine evidence, rather than fluency, lexical overlap, or label priors. We test whether the reward tracks evidence content, remains informative across evaluator strengths, and separates correct from erroneous reasoning more sharply than a supervised PRM. All probes use pre-conclusion prefixes, so recovery accuracy reflects accumulated evidence rather than the final decision.

\vspace{-3mm}
\subsection{Recovery Tracks Evidence, Not Surface Form}
\label{sec:evidence-not-surface}

Recovering the answer from a prefix does not by itself show that the prefix carries
evidence: a fluent, on-topic, or template-conforming prefix could make the label
easier to guess. To separate genuine evidence from surface form, we probe the
committee under three prefix conditions on a class-balanced set of 4{,}000 examples
per task.

\begin{figure}[t]
 \centering
 \safeincludegraphics[width=\linewidth]{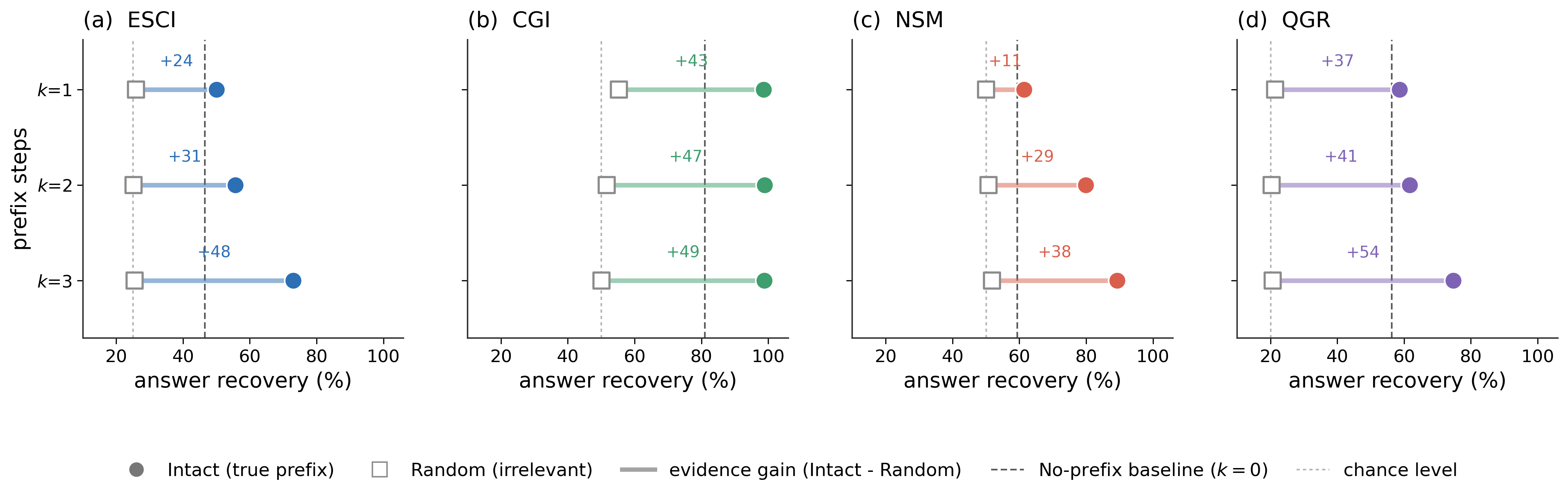}
 \caption{Committee answer recovery increases with prefix length $k$, and the
 increase comes from evidence itself. Each panel corresponds to one task (ESCI,
 CGI, NSM, QGR); the $y$ axis shows prefix steps $k=1,2,3$ and the $x$ axis shows
 answer recovery (\%). Filled circles mark Intact (true-prefix) recovery, open
 squares mark Random (irrelevant-prefix) recovery, and the connecting line labels
 the evidence gain (Intact minus Random). The black dashed line marks the
 No-prefix baseline ($k=0$); the gray dotted line marks chance level.}
 \label{fig:prefix_dumbbell}
\vspace{-5mm}
\end{figure}
\vspace{-1mm}
\begin{itemize}
 \item \textbf{Intact} contains the first $k$ steps of a policy-generated
 trajectory \textbf{that reaches the correct final answer}, so larger $k$
 supplies more evidence.
 \item \textbf{Random} replaces the prefix with a fluent, template-matched trace
 drawn from an unrelated example, preserving style and format but carrying no
 relevant evidence.
 \item \textbf{No-prefix} provides only the original input and serves as the
 committee's input-only baseline.
\end{itemize}
\vspace{-1mm}
Figure~\ref{fig:prefix_dumbbell} isolates the effect of evidence from the effect of
surface form. Random stays near the task-specific chance level at every $k$, so a
fluent but content-irrelevant prefix adds nothing. Intact instead rises with $k$,
confirming that the gain tracks how much task-relevant content the prefix carries,
not how fluent it looks. On tasks where the reasoning chain is short and already
easy to solve, this rise saturates quickly; a chain that already reaches the
correct answer has little headroom left to reveal, so a plateau is the expected
signature of a solved task, not a failure of the probe. The Intact-Random gap
isolates the prefix's own contribution, and the No-prefix baseline marks the
accuracy attainable from the input alone. Committee recovery therefore tracks
evidence, not surface form, and because the process reward during training is
computed on these prefixes, this probe characterizes the very signal
that drives optimization.

\subsection{Useful Evaluators Need Both Headroom and Stable Prefix Sensitivity}
\label{sec:probe_strength}

For answer recovery to serve as a useful process reward, the evaluator must
respond to evidence in the prefix rather than solve the task from its own
priors. This creates a capacity trade-off. A strong evaluator may recover the
label without the prefix, whereas an insufficiently adapted weak evaluator may
respond unreliably to partial evidence. To examine this trade-off, we compare
the flagship Qwen3.5-Plus model, the task-agnostic Qwen3.5-0.8B model, and our
committee.

\begin{figure*}[t]
\centering
\includegraphics[width=\textwidth]{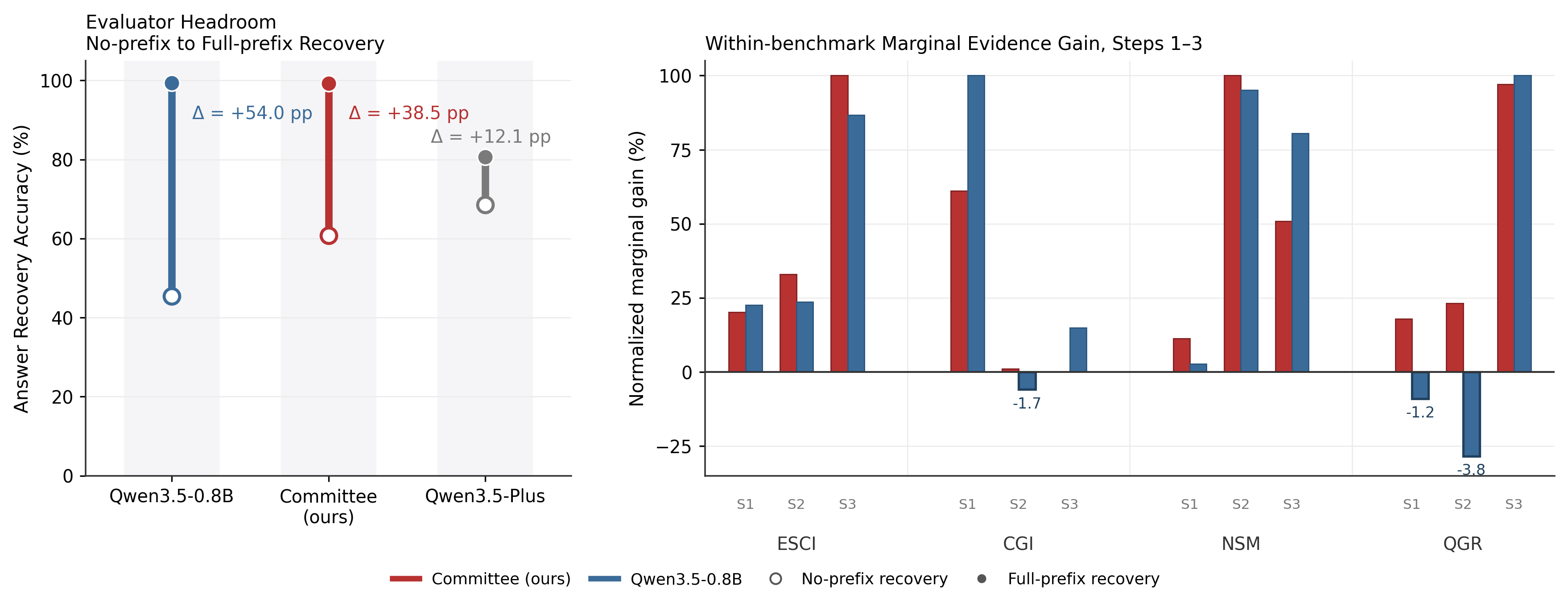}
\vspace{-2mm}
\caption{\textbf{Evaluator scale alone does not determine useful prefix sensitivity.}
\textbf{(a)} No-prefix to full-prefix recovery, averaged across four tasks.
\textbf{(b)} Marginal recovery gains over the first three reasoning steps.
Qwen3.5-Plus leaves little headroom, while Qwen3.5-0.8B exhibits negative
partial-prefix gains on CGI and QGR; the committee provides more stable
intermediate signals.}
\label{fig:evaluator_strength}
\vspace{-4mm}
\end{figure*}

\vspace{-3mm}
\paragraph{What operating region makes recovery informative?}
For an evaluator with no-prefix recovery $p_0$, full-prefix recovery $p_K$,
and prefix-$k$ recovery $\hat p_k$, the available headroom is $p_K-p_0$, and
the marginal signal at step $k$ is $g_k=\hat p_k-\hat p_{k-1}$. A strong
evaluator leaves little headroom because it can recover labels from its own
priors. An insufficiently adapted weak evaluator may retain headroom but
produce erratic or negative $g_k$ on partial prefixes. An informative evaluator
should therefore combine substantial headroom with stable intermediate signals.

Figure~\ref{fig:evaluator_strength} illustrates this trade-off. Qwen3.5-Plus
leaves limited headroom, whereas Qwen3.5-0.8B exhibits negative partial-prefix
gains on CGI and QGR. The committee retains substantial headroom while
providing more stable intermediate signals; its CGI trajectory saturates after
the first prefix step. We construct the committee by adapting members on
disjoint easy-data subsets. Standalone accuracy, diversity, and tie statistics
for the $M{=}3$ committee are reported in
App.~\ref{sec:appendix_committee_diag}.

\vspace{-4mm}
\subsection{Why the Recovery Reward Beats a Supervised PRM}
\label{sec:probe_discriminability}

A process reward is useful for GRPO only if it assigns systematically different
signals to correct and erroneous reasoning within a rollout group. We therefore
evaluate whether WISE-RM, the committee recovery reward $R_k$ from
\S\ref{sec:rl_training}, separates correct CoTs from plausible but erroneous
ones more sharply than a static step-level supervised reward model
$\mathrm{RM}^{\mathrm{sup}}_k$. We conduct the comparison on a controlled
diagnostic set containing $20{,}000$ human-verified error-free CoTs and
$80{,}000$ erroneous CoTs. The erroneous samples cover four flaw types:
Cognitive Bias, Criterion Scaling, Logical Inconsistency, and Factual
Hallucination.

\begin{figure}[t]
 \centering
 \safeincludegraphics[trim=0.0cm 0.0cm 0.0cm 0.0cm, clip, width=0.9\linewidth]{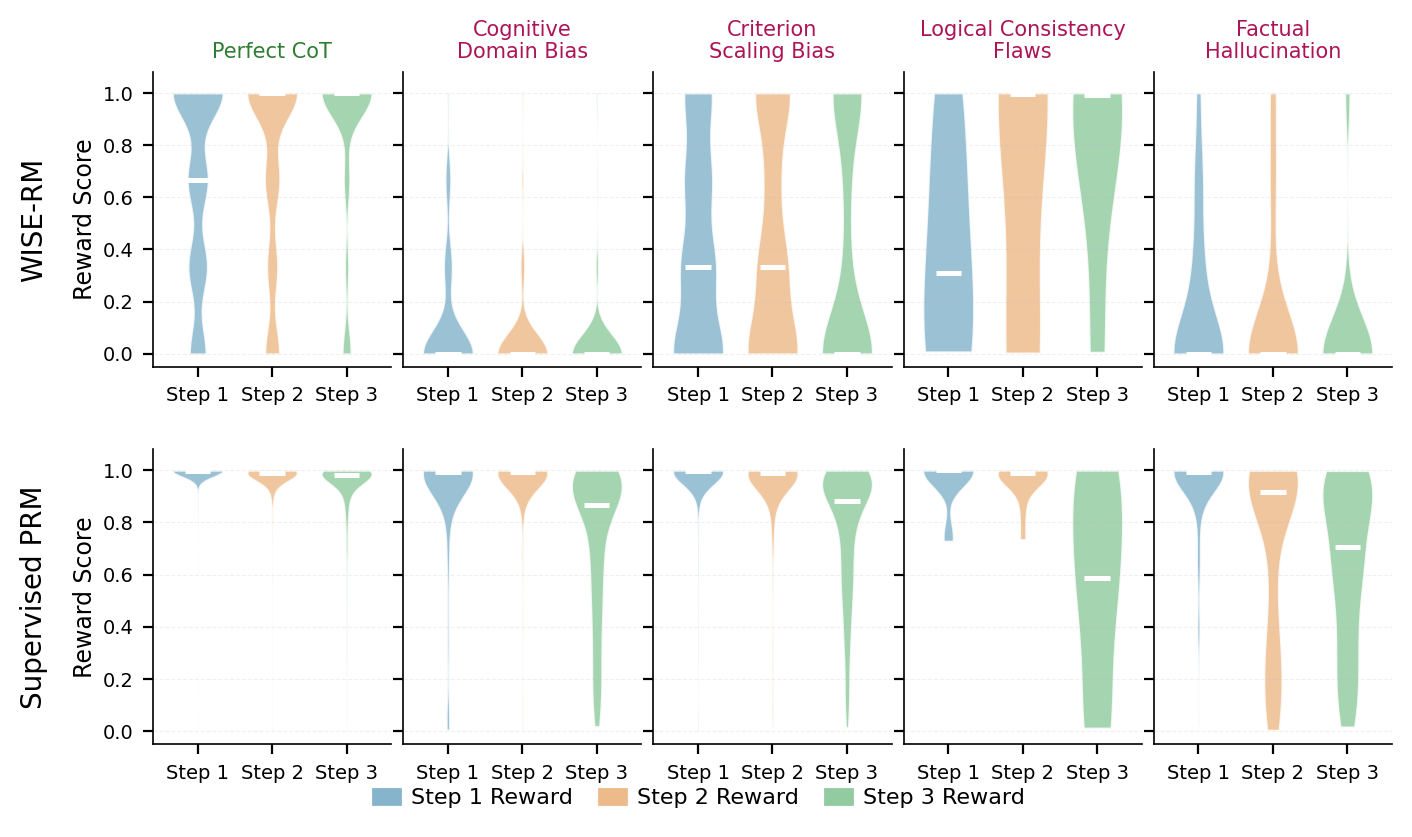}
 \caption{\textbf{WISE-RM separates Perfect from Error CoTs more sharply than
 a supervised PRM.} Reward distributions on $20$K Perfect and $80$K Error
 CoTs (four flaw types). The supervised PRM's high-score mode persists
 across all error types; WISE-RM shifts downward to the $0.0$--$0.4$ range
 on errors, providing a wider relative-advantage signal under GRPO.}
 \label{fig:violin}
\end{figure}

This separation is operationally relevant for GRPO, which learns from relative
reward differences within each rollout group. A wider gap between error-free
and erroneous CoTs therefore yields a sharper learning signal. The diagnostic
shows that answer recovery provides stronger within-group separation than the
static supervised reward model, without attributing the difference to any
single source of reward-model error.

\vspace{-4mm}
\section{Experiments}
\label{sec:experiments}

\subsection{Setup}
\vspace{-2mm}
\paragraph{Datasets and metrics.}
We evaluate on Amazon ESCI~\citep{reddy2022shoppingqueriesdatasetlargescale},
a public four-way query-product benchmark, and three industrial multimodal
benchmarks from a large social-commerce platform: QGR, NSM, and CGI
(App.~\ref{sec:appendix_dataset}). We report accuracy and per-class F1.
\vspace{-3mm}
\paragraph{Training data and protocol.}
All learned methods start from the same cold-start SFT checkpoint and draw on
the same $\sim$90k RL data pool. We construct training data by routing
oracle-generated $K$-step CoT traces according to \textit{pass@N}: trivial
instances train the committee, frontier instances initialize the policy, and
intractable instances are regenerated with oracle-provided factual hints.
PC-DPO and MR-GRPO also derive their supervision from this pool, so performance
differences primarily reflect the training objective. We report single-seed
results.
\vspace{-3mm}
\paragraph{Baselines.}
We compare WISE-GRPO with SFT, PC-DPO, outcome-reward GRPO (OR-GRPO), and
GRPO with a static supervised reward model (MR-GRPO).

\begin{table*}[t]
\centering
\scriptsize
\setlength{\tabcolsep}{2.2pt}
\renewcommand{\arraystretch}{1.08}
\resizebox{\textwidth}{!}{
\begin{tabular}{lccccc>{\columncolor{accbg}}c cccc>{\columncolor{accbg}}c ccc>{\columncolor{accbg}}c ccc>{\columncolor{accbg}}c}
\toprule
\multirow{2}{*}{\textbf{Method}}
& \multicolumn{6}{c}{\textbf{QGR}}
& \multicolumn{5}{c}{\textbf{ESCI}}
& \multicolumn{4}{c}{\textbf{CGI}}
& \multicolumn{4}{c}{\textbf{NSM}} \\
\cmidrule(lr){2-7}
\cmidrule(lr){8-12}
\cmidrule(lr){13-16}
\cmidrule(lr){17-20}
& F1$_0$ & F1$_1$ & F1$_2$ & F1$_3$ & F1$_4$ & Acc.
& F1(I) & F1(C) & F1(S) & F1(E) & Acc.
& P & R & F1 & Acc.
& P & R & F1 & Acc. \\
\midrule

\multicolumn{20}{c}{\textit{Qwen2.5-VL-3B-Instruct}} \\
\midrule
SFT
& 77.61 & 74.64 & \textbf{75.84} & 72.30 & 81.58 & 76.52
& 70.21 & \textbf{55.74} & 67.72 & 85.93 & 77.94
& 82.84 & 83.52 & 83.18 & 83.11
& 87.18 & 92.75 & 89.88 & 84.09 \\

PC-DPO
& 67.43 & 63.49 & 62.22 & 60.74 & 75.90 & 66.28
& 59.48 & 19.74 & 57.33 & 81.97 & 70.65
& 77.42 & 75.95 & 76.68 & 76.90
& 82.12 & 88.93 & 85.39 & 76.81 \\

OR-GRPO
& 73.68 & 70.18 & 70.54 & 67.23 & 79.98 & 72.54
& 66.74 & 42.91 & 62.55 & 85.27 & 75.31
& 81.53 & 81.49 & 81.51 & 81.51
& 87.75 & 93.87 & 90.71 & 85.34 \\

MR-GRPO
& 72.91 & 69.45 & 69.78 & 66.53 & 79.12 & 71.78
& 65.50 & 42.91 & 60.83 & 84.51 & 74.17
& 80.74 & 80.70 & 80.72 & 80.72
& 87.40 & 93.21 & 90.21 & 84.59 \\

\textbf{WISE-GRPO}
& \textbf{79.16} & \textbf{76.19} & 74.32 & \textbf{73.71} & \textbf{82.83} & \textbf{77.38}
& \textbf{71.80} & 50.56 & \textbf{68.82} & \textbf{87.15} & \textbf{78.95}
& \textbf{83.79} & \textbf{84.52} & \textbf{84.15} & \textbf{84.08}
& \textbf{89.53} & \textbf{95.19} & \textbf{92.27} & \textbf{87.85} \\

\midrule
\multicolumn{20}{c}{\textit{Qwen3-VL-4B-Instruct}} \\
\midrule
SFT
& 79.88 & 78.46 & 79.23 & 76.12 & 83.99 & 79.62
& 75.12 & 85.78 & 67.15 & 74.64 & 76.34
& 86.13 & 85.97 & 86.05 & 86.06
& 87.69 & 93.41 & 90.46 & 84.99 \\

PC-DPO
& 72.60 & 71.46 & 71.91 & 69.33 & 76.40 & 72.40
& 67.93 & 76.81 & 60.80 & 67.51 & 68.70
& 81.03 & 78.85 & 79.93 & 80.20
& 82.47 & 89.59 & 85.89 & 77.56 \\

OR-GRPO
& 80.66 & 79.25 & 80.02 & 76.92 & 84.86 & 80.42
& 76.21 & 86.27 & 68.15 & 75.73 & 77.24
& 87.43 & 87.16 & 87.30 & 87.32
& 88.36 & 94.53 & 91.34 & 86.35 \\

MR-GRPO
& 79.45 & 78.05 & 78.82 & 75.76 & 83.53 & 79.20
& 75.08 & 85.00 & 67.12 & 74.61 & 76.06
& 86.77 & 86.50 & 86.63 & 86.66
& 88.02 & 93.87 & 90.85 & 85.59 \\

\textbf{WISE-GRPO}
& \textbf{82.26} & \textbf{80.79} & \textbf{81.55} & \textbf{78.46} & \textbf{86.51} & \textbf{82.00}
& \textbf{77.86} & \textbf{87.79} & \textbf{69.71} & \textbf{77.37} & \textbf{78.84}
& \textbf{88.89} & \textbf{88.61} & \textbf{88.75} & \textbf{88.77}
& \textbf{89.59} & \textbf{95.85} & \textbf{92.62} & \textbf{88.35} \\

\bottomrule
\end{tabular}
}
\vspace{-1mm}
\caption{
Performance comparison of WISE-GRPO and baseline methods across four benchmarks.
Results are grouped by benchmark and metric, with methods listed on the left.
For ESCI, classes are (I: Irrelevant, C: Complement, S: Substitute, E: Exact). For QGR, F1$_k$ denotes the F1 score of class $k$.
For CGI and NSM, P/R/F1 are reported on the positive classes, i.e., identical-pair and same-SPU classes, respectively.
The best result for each metric under each backbone is shown in bold.
}
\label{tab:main_results}
\end{table*}

\subsection{Main Results}
\label{sec:main_results}

Table~\ref{tab:main_results} compares WISE-GRPO with the baselines across four
benchmarks and two multimodal backbones~\citep{bai2025qwen25vltechnicalreport,
bai2025qwen3vltechnicalreport}. WISE-GRPO achieves the highest accuracy in all
eight backbone--benchmark settings without step-level human annotation.

OR-GRPO yields mixed and generally modest gains over SFT, indicating that
final-answer correctness alone does not reliably shape the intermediate
reasoning behavior targeted here. MR-GRPO consistently underperforms OR-GRPO,
suggesting that dense supervision from a static reward model is insufficient
when the reward cannot sharply separate correct from plausible but erroneous
CoTs. The diagnostic in \S4.3 provides supporting evidence for this
interpretation.

\begin{table*}[t]
\centering
\scriptsize
\setlength{\tabcolsep}{2.2pt}
\renewcommand{\arraystretch}{1.08}
\resizebox{\textwidth}{!}{
\begin{tabular}{lccccc>{\columncolor{accbg}}c cccc>{\columncolor{accbg}}c ccc>{\columncolor{accbg}}c ccc>{\columncolor{accbg}}c}
\toprule
\multirow{2}{*}{\textbf{Paradigm}}
& \multicolumn{6}{c}{\textbf{QGR}} & \multicolumn{5}{c}{\textbf{ESCI}} & \multicolumn{4}{c}{\textbf{CGI}} & \multicolumn{4}{c}{\textbf{NSM}} \\
\cmidrule(lr){2-7}
\cmidrule(lr){8-12}
\cmidrule(lr){13-16}
\cmidrule(lr){17-20}
& F1$_0$ & F1$_1$ & F1$_2$ & F1$_3$ & F1$_4$ & Acc.
& F1(I) & F1(C) & F1(S) & F1(E) & Acc.
& P & R & F1 & Acc.
& P & R & F1 & Acc. \\
\midrule
\multicolumn{20}{c}{\textit{Qwen2.5-VL-3B-Instruct}} \\
\midrule
Pre-CoT
& 78.97 & \textbf{76.24} & \textbf{77.49} & \textbf{76.63} & 71.22 & 75.90
& \textbf{79.09} & \textbf{75.89} & \textbf{74.98} & 78.64 & 77.20
& 80.38 & 80.70 & 80.54 & 80.50
& 89.23 & 90.58 & 89.90 & 84.49 \\
\textbf{Post-CoT}
& \textbf{79.16} & 76.19 & 74.32 & 73.71 & \textbf{82.83} & \textbf{77.38}
& 71.80 & 50.56 & 68.82 & \textbf{87.15} & \textbf{78.95}
& \textbf{83.79} & \textbf{84.52} & \textbf{84.15} & \textbf{84.08}
& \textbf{89.53} & \textbf{95.19} & \textbf{92.27} & \textbf{87.85} \\
\midrule
\multicolumn{20}{c}{\textit{Qwen3-VL-4B-Instruct}} \\
\midrule
Pre-CoT
& \textbf{82.48} & 80.58 & \textbf{82.00} & \textbf{80.65} & 77.33 & 80.50
& \textbf{79.43} & 81.96 & \textbf{73.30} & 76.61 & 77.80
& 86.31 & 86.76 & 86.53 & 86.50
& \textbf{89.97} & 91.57 & 90.76 & 85.79 \\
\textbf{Post-CoT}
& 82.26 & \textbf{80.79} & 81.55 & 78.46 & \textbf{86.51} & \textbf{82.00}
& 77.86 & \textbf{87.79} & 69.71 & \textbf{77.37} & \textbf{78.84}
& \textbf{88.89} & \textbf{88.61} & \textbf{88.75} & \textbf{88.77}
& 89.59 & \textbf{95.85} & \textbf{92.62} & \textbf{88.35} \\
\bottomrule
\end{tabular}}
\vspace{-1mm}
\caption{Comparison between reason-first Pre-CoT and answer-first Post-CoT. Post-CoT is the default paradigm in WISE-GRPO. Metric definitions follow Table~\ref{tab:ablation_two_stage}; bold indicates the best result per metric and backbone.}
\label{tab:ablation_post_cot}
\end{table*}

\begin{figure}[t]
 \centering
 \safeincludegraphics[width=\linewidth]{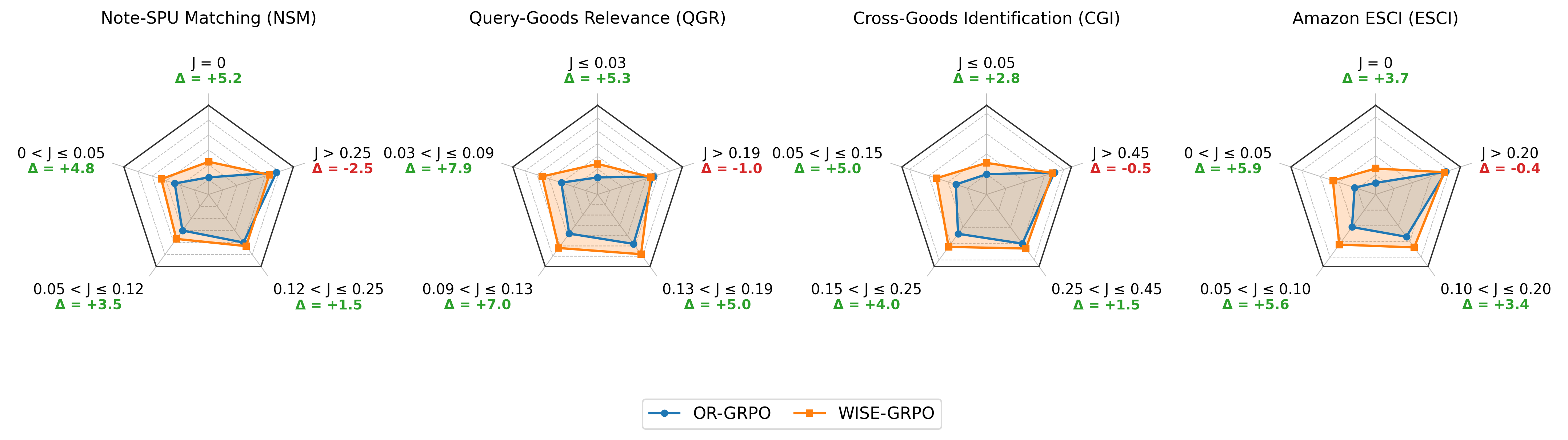}
 \caption{\textbf{Gains of WISE-GRPO over OR-GRPO concentrate where lexical
 shortcuts fail.} Accuracy delta ($\Delta$) across quantile bins of
 query-product Jaccard overlap $J$. In the lowest-overlap bin gains range from $+2.8\%$ (CGI) to $+5.3\%$
 (QGR), peaking at $+7.9\%$ (QGR) in low-to-mid overlap bins; in the
 highest-overlap bins the delta turns slightly negative---step-level supervision provides little
 additional value when lexical cues alone suffice.}
 \label{fig:jaccard_binning}
\end{figure}
\subsection{Ablation Studies}
\label{sec:ablations}

We jointly ablate the CoT SFT cold start, reasoning order, and step-weighting scheme. Table~\ref{tab:ablation_two_stage} shows that the two-stage pipeline consistently outperforms either component in isolation across all tasks and both backbones. CoT SFT supplies the policy with a structured reasoning prior before RL, while subsequent optimization further improves the decision boundaries learned from this initialization. The advantage is particularly clear on the multi-class QGR and ESCI benchmarks, where the policy must distinguish fine-grained relevance levels rather than make a binary match decision.

Table~\ref{tab:ablation_post_cot} compares the two output orders and shows that answer-first Post-CoT achieves higher overall accuracy than Pre-CoT in all eight backbone--benchmark settings. This result supports the use of an upfront answer as a stable decision anchor, while still allowing the reasoning trace to expose the evidence needed for prefix recovery. Finally, Table~\ref{tab:ablation_stepwise} shows that progressive weighting improves over uniform weighting in all eight settings, with an average gain of $1.48$ accuracy points. The largest gains occur on QGR and ESCI, consistent with the motivation for assigning greater weight to later integrative steps.

\begin{table*}[t]
\centering
\scriptsize
\setlength{\tabcolsep}{2.2pt}
\renewcommand{\arraystretch}{1.08}
\resizebox{\textwidth}{!}{
\begin{tabular}{lccccc>{\columncolor{accbg}}c cccc>{\columncolor{accbg}}c ccc>{\columncolor{accbg}}c ccc>{\columncolor{accbg}}c}
\toprule
\multirow{2}{*}{\textbf{Method}}
& \multicolumn{6}{c}{\textbf{QGR}} & \multicolumn{5}{c}{\textbf{ESCI}} & \multicolumn{4}{c}{\textbf{CGI}} & \multicolumn{4}{c}{\textbf{NSM}} \\
\cmidrule(lr){2-7}
\cmidrule(lr){8-12}
\cmidrule(lr){13-16}
\cmidrule(lr){17-20}
& F1$_0$ & F1$_1$ & F1$_2$ & F1$_3$ & F1$_4$ & Acc.
& F1(I) & F1(C) & F1(S) & F1(E) & Acc.
& P & R & F1 & Acc.
& P & R & F1 & Acc. \\
\midrule
\multicolumn{20}{c}{\textit{Qwen2.5-VL-3B-Instruct}} \\
\midrule
SFT
& 67.90 & 59.66 & 57.90 & 57.67 & 70.86 & 62.84
& 63.71 & 38.83 & 60.61 & 79.36 & 65.26
& 72.97 & 73.69 & 73.33 & 73.20
& 80.93 & 87.22 & 83.96 & 74.60 \\
RL
& 73.00 & 65.01 & 62.15 & 63.55 & 75.80 & 67.96
& 71.37 & 49.78 & 67.66 & 85.13 & 72.71
& 76.46 & 77.29 & 76.87 & 76.75
& 85.31 & 90.32 & 87.74 & 80.77 \\
\textbf{SFT+RL}
& \textbf{79.16} & \textbf{76.19} & \textbf{74.32} & \textbf{73.71} & \textbf{82.83} & \textbf{77.38}
& \textbf{71.80} & \textbf{50.56} & \textbf{68.82} & \textbf{87.15} & \textbf{78.95}
& \textbf{83.79} & \textbf{84.52} & \textbf{84.15} & \textbf{84.08}
& \textbf{89.53} & \textbf{95.19} & \textbf{92.27} & \textbf{87.85} \\
\midrule
\multicolumn{20}{c}{\textit{Qwen3-VL-4B-Instruct}} \\
\midrule
SFT
& 73.78 & 65.48 & 62.66 & 64.26 & 77.13 & 68.66
& 67.16 & 62.88 & 58.47 & 69.36 & 64.46
& 77.43 & 78.20 & 77.81 & 77.70
& 81.95 & 89.13 & 85.39 & 76.76 \\
RL
& 79.05 & 71.73 & 69.58 & 70.38 & 80.68 & 74.32
& 74.71 & 69.94 & 67.25 & 76.84 & 72.20
& 81.49 & 82.30 & 81.89 & 81.80
& 85.96 & 91.17 & 88.49 & 81.93 \\
\textbf{SFT+RL}
& \textbf{82.26} & \textbf{80.79} & \textbf{81.55} & \textbf{78.46} & \textbf{86.51} & \textbf{82.00}
& \textbf{77.86} & \textbf{87.79} & \textbf{69.71} & \textbf{77.37} & \textbf{78.84}
& \textbf{88.89} & \textbf{88.61} & \textbf{88.75} & \textbf{88.77}
& \textbf{89.59} & \textbf{95.85} & \textbf{92.62} & \textbf{88.35} \\
\bottomrule
\end{tabular}}
\vspace{-1mm}
\caption{Ablation study on the two-stage training pipeline. ``RL'' denotes RL-only training without the CoT SFT cold start, ``SFT'' denotes CoT SFT-only training, and ``SFT+RL'' denotes the complete pipeline. For QGR, F1$_k$ denotes class-$k$ F1. For ESCI, I, C, S, and E denote Irrelevant, Complementary, Substitute, and Exact, respectively. For CGI and NSM, P/R/F1 are reported on the positive classes. Bold indicates the best result per metric and backbone.}
\label{tab:ablation_two_stage}
\end{table*}

\begin{figure}[t]
 \centering
 \safeincludegraphics[width=1.0\linewidth]{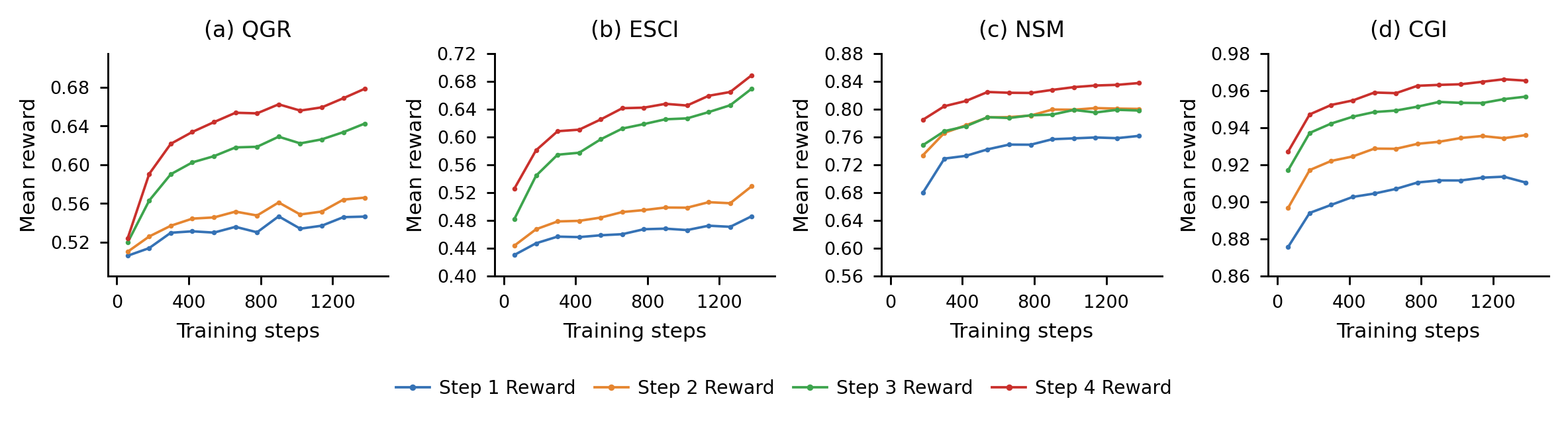}
 \caption{\textbf{Step-level rewards climb continuously during WISE-GRPO
 training on all four benchmarks}, indicating gradual alignment of the
 policy's reasoning with the evidence organization recognized by the
 committee.}
 \label{fig:reward_climbing}
\end{figure}

\begin{table*}[t]
\centering
\scriptsize
\setlength{\tabcolsep}{2.2pt}
\renewcommand{\arraystretch}{1.08}
\resizebox{\textwidth}{!}{
\begin{tabular}{lccccc>{\columncolor{accbg}}c cccc>{\columncolor{accbg}}c ccc>{\columncolor{accbg}}c ccc>{\columncolor{accbg}}c}
\toprule
\multirow{2}{*}{\textbf{Weighting}}
& \multicolumn{6}{c}{\textbf{QGR}} & \multicolumn{5}{c}{\textbf{ESCI}} & \multicolumn{4}{c}{\textbf{CGI}} & \multicolumn{4}{c}{\textbf{NSM}} \\
\cmidrule(lr){2-7}
\cmidrule(lr){8-12}
\cmidrule(lr){13-16}
\cmidrule(lr){17-20}
& F1$_0$ & F1$_1$ & F1$_2$ & F1$_3$ & F1$_4$ & Acc.
& F1(I) & F1(C) & F1(S) & F1(E) & Acc.
& P & R & F1 & Acc.
& P & R & F1 & Acc. \\
\midrule
\multicolumn{20}{c}{\textit{Qwen2.5-VL-3B-Instruct}} \\
\midrule
Uniform
& 77.37 & 75.90 & 72.63 & \textbf{74.59} & 75.98 & 75.30
& 70.33 & \textbf{54.18} & 67.15 & 85.42 & 77.10
& 82.48 & 83.79 & 83.13 & 83.00
& 89.41 & 93.48 & 91.40 & 86.60 \\
\textbf{Progressive}
& \textbf{79.16} & \textbf{76.19} & \textbf{74.32} & 73.71 & \textbf{82.83} & \textbf{77.38}
& \textbf{71.80} & 50.56 & \textbf{68.82} & \textbf{87.15} & \textbf{78.95}
& \textbf{83.79} & \textbf{84.52} & \textbf{84.15} & \textbf{84.08}
& \textbf{89.53} & \textbf{95.19} & \textbf{92.27} & \textbf{87.85} \\
\midrule
\multicolumn{20}{c}{\textit{Qwen3-VL-4B-Instruct}} \\
\midrule
Uniform
& 80.40 & 79.07 & 81.39 & \textbf{79.04} & 82.08 & 80.38
& 74.11 & 85.88 & \textbf{71.08} & 76.81 & 76.90
& 87.53 & 88.40 & 87.96 & 87.90
& 89.54 & 94.20 & 91.81 & 87.20 \\
\textbf{Progressive}
& \textbf{82.26} & \textbf{80.79} & \textbf{81.55} & 78.46 & \textbf{86.51} & \textbf{82.00}
& \textbf{77.86} & \textbf{87.79} & 69.71 & \textbf{77.37} & \textbf{78.84}
& \textbf{88.89} & \textbf{88.61} & \textbf{88.75} & \textbf{88.77}
& \textbf{89.59} & \textbf{95.85} & \textbf{92.62} & \textbf{88.35} \\
\bottomrule
\vspace{-3mm}
\end{tabular}}
\vspace{-1mm}
\caption{Ablation study of step-wise reward weighting. Uniform assigns equal weights across steps, whereas Progressive uses the proposed schedule. Metric definitions follow Table~\ref{tab:ablation_two_stage}; boldface marks the best result for each metric and backbone.
}
\label{tab:ablation_stepwise}
\end{table*}

\vspace{-1mm}
\section{What Evidence-Recovery Rewards Change}
\label{sec:behavior}

\vspace{-1mm}
\subsection{Gains Concentrate Beyond Lexical Shortcuts}
\label{sec:analysis_jaccard}

If WISE-GRPO's gains come from cross-modal reasoning rather than surface
matching, they should concentrate where surface matching fails. Using the
Jaccard overlap $J(A,B)=|A\cap B|/|A\cup B|$ between the query and product
text as a proxy for textual-shortcut strength, we partition each test set into
five quantile bins of $J$ and compute the accuracy gap $\Delta$ between
WISE-GRPO and OR-GRPO within each bin.

Figure~\ref{fig:jaccard_binning} supports this prediction. WISE-GRPO improves
over OR-GRPO throughout the low- and mid-overlap bins, where lexical cues are
weak or insufficient for reliable discrimination. The gains are most pronounced
in the low-to-mid overlap regime, where lexical evidence is present but does
not determine the label. By contrast, performance becomes slightly worse in the
highest-overlap bin, where lexical matching alone often makes the label readily
identifiable and leaves little room for step-level supervision to help.

\vspace{-1mm}
\subsection{Suppressing Forced Associations}
\label{sec:analysis_behavior_evolution}

The climb of step-level rewards during training
(Figure~\ref{fig:reward_climbing}) suggests the policy's reasoning is
converging toward the committee's expected evidence organization. To test
whether this reshapes inference-time behavior, we quantify \emph{forced
association}—the reward-hacking behavior in which the policy uses hedging
rhetoric to bridge a logical gap to the target label without evidence
support. Let $R_t$ be the response set at training checkpoint $t$ and $A(r)$
the set of forced-association phrases extracted from response $r$ by an
LLM-as-a-Judge~\citep{li2024llmsasjudgescomprehensivesurveyllmbased}. We report
two complementary metrics:
\begin{equation}
 \mathrm{FAR}_t = \frac{\sum_{r\in R_t}\mathbf{1}[|A(r)|>0]}{|R_t|},
 \qquad
 \mathrm{FAD}_t = \frac{1000\cdot\sum_{r\in R_t}|A(r)|}{\sum_{r\in R_t}|r|}.
\end{equation}

Both metrics decline substantially for WISE-GRPO as training progresses, while
the OR-GRPO baseline remains persistently high
(App.~\ref{sec:appendix_forced_association}). The policy-entropy trajectories
tell a compatible story: the baseline's entropy decreases while its
FAR stays elevated—convergence to a shortcut-reliant strategy; WISE-GRPO
shows a simultaneous decline in both entropy and hallucination frequency---convergence toward evidence-grounded
reasoning~\citep{jin2026revisitingentropyreinforcementlearning}.
\vspace{-1mm}
\section{Discussion and Conclusion}
\vspace{-1mm}
We introduced WISE-GRPO, an annotation-free process-reward framework for
multimodal e-commerce relevance. Its central idea is to treat process
supervision as evidence recovery: a reasoning prefix receives credit when it
allows an independent evaluator, without access to the policy answer, to
recover the correct label. This criterion turns the otherwise subjective
question of whether a reasoning step is good into a concrete continuation
test. Across four benchmarks and two multimodal backbones, WISE-GRPO achieves
the highest accuracy among the evaluated methods and consistently improves over
outcome-only GRPO without human step-level process annotation.

Our results suggest that useful Process Rewards need not be learned as static
step classifiers. Instead, they can be induced from whether evidence
accumulated in a prefix changes an evaluator's ability to complete the
decision. The intact-prefix and random-prefix controls support this
interpretation: recovery improves with task-relevant evidence, but not with
fluent, template-matched text from unrelated examples. The resulting reward
therefore targets a property that outcome-only rewards leave unspecified,
namely whether the intermediate reasoning makes the final decision
independently recoverable.

The evaluator analysis further highlights that scale alone is not sufficient
for this role. Strong evaluators can solve an instance from their own priors
and leave little room for prefix evidence, while a task-agnostic weak model can
respond unreliably to partial evidence. The easy-data committee occupies a more
useful operating region: it retains headroom for evidence while producing
stable intermediate recovery signals. This finding suggests a broader design
principle for verifier-based RL: evaluator capability should be matched to the
information that a partial trajectory is expected to reveal, rather than simply
maximized.

WISE-GRPO adds training-time verification over reasoning prefixes, while
committee members are queried concurrently and inference uses only the policy
model. The framework is especially natural for discriminative tasks with a
small, verifiable label space, but its underlying perspective is broader.
Future work can develop richer recovery criteria for open-ended generation and
adapt evaluator committees to new domains with different decision policies.

\clearpage

\section*{AI Use Statement}

In this work, we used generative AI models to construct synthetic structured
reasoning traces for training and to support the implementation and analysis of
our experiments. We also used generative AI tools for language editing and for
parts of the experimental code. All AI-assisted outputs, including generated
training data, code, text, and figures, were reviewed and validated by the
authors. The authors take full responsibility for the final content of this
work, including all claims, experimental results, and artifacts produced with
the aid of generative AI.
\section*{Ethics Statement}
All proprietary industrial datasets used in this study (QGR, NSM, and CGI) have undergone strict desensitization and anonymization prior to research use. None of these datasets contain any personally identifiable information (PII). All data collection, processing, and experimental procedures strictly comply with the platform's privacy policies and applicable regulatory and compliance requirements.

\bibliography{custom}
\bibliographystyle{iclr2027_conference}

\appendix

\section{Committee Composition and Evaluator Strength}
\label{sec:appendix_committee_diag}

This appendix provides the full diagnostics summarized in
\S\ref{sec:reward_analysis}: standalone accuracy of each committee member,
committee-size and diversity statistics, and per-length recovery curves for
evaluators of different strength.

\paragraph{Standalone accuracy and committee size.}
Table~\ref{tab:committee_size} reports each weak model's no-prefix accuracy
($M{=}1$) and the majority vote ($M{=}3$). Every member's standalone accuracy
is far below its full-prefix ceiling (e.g., $\sim$59\% vs.\ 99.95\% on QGR),
confirming genuine reliance on prefix evidence. The gain of $M{=}3$ over the
single-model average is concentrated in evidence-scarce settings; the core
conclusions (random $\approx$ chance, correct $\approx$ ceiling) hold
regardless of $M$. We use $M{=}3$ rather than $M{=}2$ to avoid frequent ties
under sparse evidence: no-prefix tie rates under $M{=}2$ reach
$33.9/40.3/40.5\%$ on ESCI/NSM/QGR, versus a no-majority rate of only
$6.3/8.1\%$ (ESCI/QGR) under $M{=}3$.

\begin{table}[h]
\centering
\small
\caption{Standalone (no-prefix) accuracy (\%) of the three weak models and
their $M{=}3$ majority vote.}
\label{tab:committee_size}
\begin{tabular}{lccccc}
\toprule
\textbf{Dataset} & RM1 & RM2 & RM3 & $M{=}1$ avg & $M{=}3$ vote \\
\midrule
ESCI & 47.16 & 46.82 & 45.87 & 46.62 & 48.53 \\
CGI & 79.77 & 78.59 & 78.59 & 78.98 & 78.28 \\
NSM & 63.88 & 57.15 & 56.90 & 59.31 & 60.25 \\
QGR & 53.97 & 55.82 & 59.09 & 56.29 & 59.37 \\
\bottomrule
\end{tabular}
\end{table}

\paragraph{Committee diversity.}
Table~\ref{tab:committee_kappa} reports multi-rater Fleiss' $\kappa$ under the
no-prefix condition, along with accuracy when the three members agree versus
disagree. $\kappa$ ranges from $0.17$ to $0.73$, far from identical copies, and
the disagreement is systematic: on NSM, one member favors ``match'' ($\sim$68\%)
while the other two favor ``non-match'' ($\sim$69--74\%). This complementarity,
induced by disjoint easy-data training, is what majority voting exploits.

\begin{table}[h]
\centering
\small
\caption{Committee diversity under the no-prefix condition.}
\label{tab:committee_kappa}
\begin{tabular}{lccc}
\toprule
\textbf{Dataset} & Fleiss' $\kappa$ & Acc.\ when agreeing & Acc.\ when disagreeing \\
\midrule
ESCI & 0.507 & 58.5\% & 37.6\% \\
CGI & 0.728 & 88.3\% & 52.1\% \\
NSM & 0.172 & 72.3\% & 52.3\% \\
QGR & 0.488 & 74.9\% & 47.5\% \\
\bottomrule
\end{tabular}
\end{table}

\paragraph{Per-length recovery under different evaluator strength.}
Table~\ref{tab:strength_full} gives the per-length curves underlying
Figure~\ref{fig:evaluator_strength}. Qwen3.5-0.8B is non-monotone in prefix
length (e.g., $24.8\!\to\!21.0$ on QGR and $96.9\!\to\!95.2$ on CGI from $k{=}1$
to $k{=}2$), while our committee responds smoothly to additional evidence; its
near-ceiling CGI curve saturates, which is the expected signature of a solved
task rather than instability.

\begin{table}[h]
\centering
\small
\setlength{\tabcolsep}{5pt}
\caption{Recovery accuracy (\%) at each prefix length for Qwen3.5-0.8B and our
committee.}
\label{tab:strength_full}
\begin{tabular}{llcccc}
\toprule
\textbf{Task} & \textbf{Evaluator} & $k{=}1$ & $k{=}2$ & $k{=}3$ & \textbf{Full} \\
\midrule
\multirow{2}{*}{ESCI} & Qwen3.5-0.8B & 29.80 & 33.90 & 48.90 & 99.60 \\
 & Committee (ours) & 50.03 & 55.72 & 73.00 & 99.56 \\
\midrule
\multirow{2}{*}{CGI} & Qwen3.5-0.8B & 96.90 & 95.20 & 99.50 & 100.00 \\
 & Committee (ours) & 98.60 & 98.93 & 98.89 & 98.80 \\
\midrule
\multirow{2}{*}{NSM} & Qwen3.5-0.8B & 62.30 & 79.90 & 94.80 & 98.10 \\
 & Committee (ours) & 61.40 & 79.91 & 89.33 & 98.59 \\
\midrule
\multirow{2}{*}{QGR} & Qwen3.5-0.8B & 24.80 & 21.00 & 34.40 & 99.90 \\
 & Committee (ours) & 58.66 & 61.72 & 74.70 & 99.95 \\
\bottomrule
\end{tabular}
\end{table}

\section{Analytical Discussion of Recovery Behavior}
\label{sec:appendix_analysis}

This appendix expands the lightweight design characterizations used in the main
text. They are design analyses rather than formal guarantees of downstream
policy improvement.

\paragraph{Why later steps deserve larger weights.}
Along a correctly structured trace, later prefixes cannot contain less
label-relevant information than their predecessors, since each additional step
can only add evidence. This motivates, but does not mathematically force,
progressive weighting: our task template places evidence extraction early and
business-rule integration late, so later steps are more directly connected to
the final judgment. A finite, imperfect committee may still produce locally
non-monotone empirical accuracy, as CGI's saturated curve illustrates.

\paragraph{Evaluator operating region (\S\ref{sec:probe_strength}).}
The step signal $\Delta_k=\hat p_k-p_0$ becomes small when a strong evaluator
already solves the input without a prefix. Conversely, a task-agnostic weak
evaluator can have a large endpoint gain but an unstable intermediate curve.
The desired operating region is therefore empirical rather than universal:
$p_0$ should leave headroom, $p_K$ should be high, and the intermediate curve
should respond smoothly to relevant evidence. Table~\ref{tab:strength_full}
checks these three properties directly.

\paragraph{Committee variance.}
Treating each member's step reward as a random variable with equal marginal
variance $\sigma^2$ and average pairwise correlation $\bar\rho$, the variance of
the $M$-member average is $\sigma^2[1+(M-1)\bar\rho]/M$. Independent errors
($\bar\rho=0$) recover the usual $\sigma^2/M$ rate; positive correlation creates
an asymptotic floor. Disjoint training subsets aim to reduce correlation, and
the observed $\kappa\in[0.17,0.73]$ confirms non-identical behavior. Our choice
$M=3$ is motivated mainly by tie avoidance and inference cost, not by a claim of
optimality.

\section{Forced Association Evaluation: Full Details}
\label{sec:appendix_forced_association}

This section supplements the forced-association evaluation in
\S\ref{sec:analysis_behavior_evolution}, including metric definitions, judge
model setting, extraction prompt, and alignment dynamics.

\subsection{Definitions}
\label{sec:appendix_definitions}

In RL with sparse outcome rewards, models are susceptible to reward hacking via
\emph{forced association}—the behavior where a model, upon encountering
attribute conflicts in multimodal evidence, bypasses objective negation or
downgrading and uses hedging or compromising rhetoric to bridge a gap to the
target label. Let $R_t$ denote the response set at training checkpoint $t$,
$A(r)$ the phrases extracted from $r$ by the judge, and $|r|$ the total word
count of $r$. FAR (breadth) and FAD (density per 1{,}000 words) are defined in
Eq.~\ref{eq:far}--\ref{eq:fad}.

\begin{equation}
 \mathrm{FAR}_t =
 \frac{\sum_{r\in R_t}\mathbf{1}\big[|A(r)|>0\big]}{|R_t|}
 \label{eq:far}
\end{equation}
\begin{equation}
 \mathrm{FAD}_t =
 \frac{1000\cdot\sum_{r\in R_t}|A(r)|}{\sum_{r\in R_t}|r|}
 \label{eq:fad}
\end{equation}

\subsection{Judge model and evaluation setup}
\label{sec:appendix_judge}

We employ Gemini-3-Flash-Preview as the semantic extraction judge to avoid bias from a judge drawn from the same model family as the policies
under evaluation. Temperature is set to $0.0$ and outputs
restricted to strict JSON. Both compared models generate full reasoning
rollouts at selected checkpoints, followed by independent extraction. We
validate the judge against human annotation on $200$ sampled cases ($97\%$
agreement) and confirm the extraction is stable across two different judge
LLMs.

\subsection{Extraction prompt}
\label{sec:appendix_prompt}

Unlike approaches that rely on large models for subjective scoring, we frame the
evaluation as an objective text-span matching task by requiring the judge to
extract verbatim quotes.

\begin{tcolorbox}[promptbox, title={System Prompt for Forced Association Extraction}]
\raggedright
Please act as a rigorous language analysis expert and read the thinking process
of a large language model performing a product matching/relevance analysis
task.\\[4pt]

\textbf{Your task is:} Extract all core phrases or half-sentences that
constitute forced association.\\[4pt]

When the model discovers obvious inconsistencies in core features between two
entities, it may use compromising, ambiguous, or forcefully rationalizing
expressions to arrive at a relevant or matching conclusion. Typical feature
words include but are not limited to: \textit{to a certain extent, arguably,
roughly matches, has some overlap, not exactly the same but, barely
acceptable}, etc.\\[4pt]

\textbf{Extraction Requirements:}\\
\quad 1.~It must be a verbatim quote from the original text without altering
 a single word.\\
\quad 2.~Do not extract entire long sentences; only extract the core phrase or
 half-sentence containing the compromising or ambiguous semantics,
 recommended length is between 5 and 20 characters.\\
\quad 3.~If the original text merely describes objective facts or ultimately
 reaches a mismatched conclusion, do not extract anything.\\
\quad 4.~If no such phrases are found, output an empty list \texttt{[]}.\\[4pt]

\textbf{Thinking process:}\\
\quad \texttt{\{thinking\_content\}}\\[4pt]

Please output strictly valid JSON without any other text or markdown tags, in
the format:\\
\quad \texttt{\{"phrases": ["phrase1", "phrase2"]\}}
\end{tcolorbox}

\subsection{Alignment dynamics}
\label{sec:appendix_dynamics}

\begin{figure}[!t]
 \centering
 \safeincludegraphics[width=0.95\linewidth]{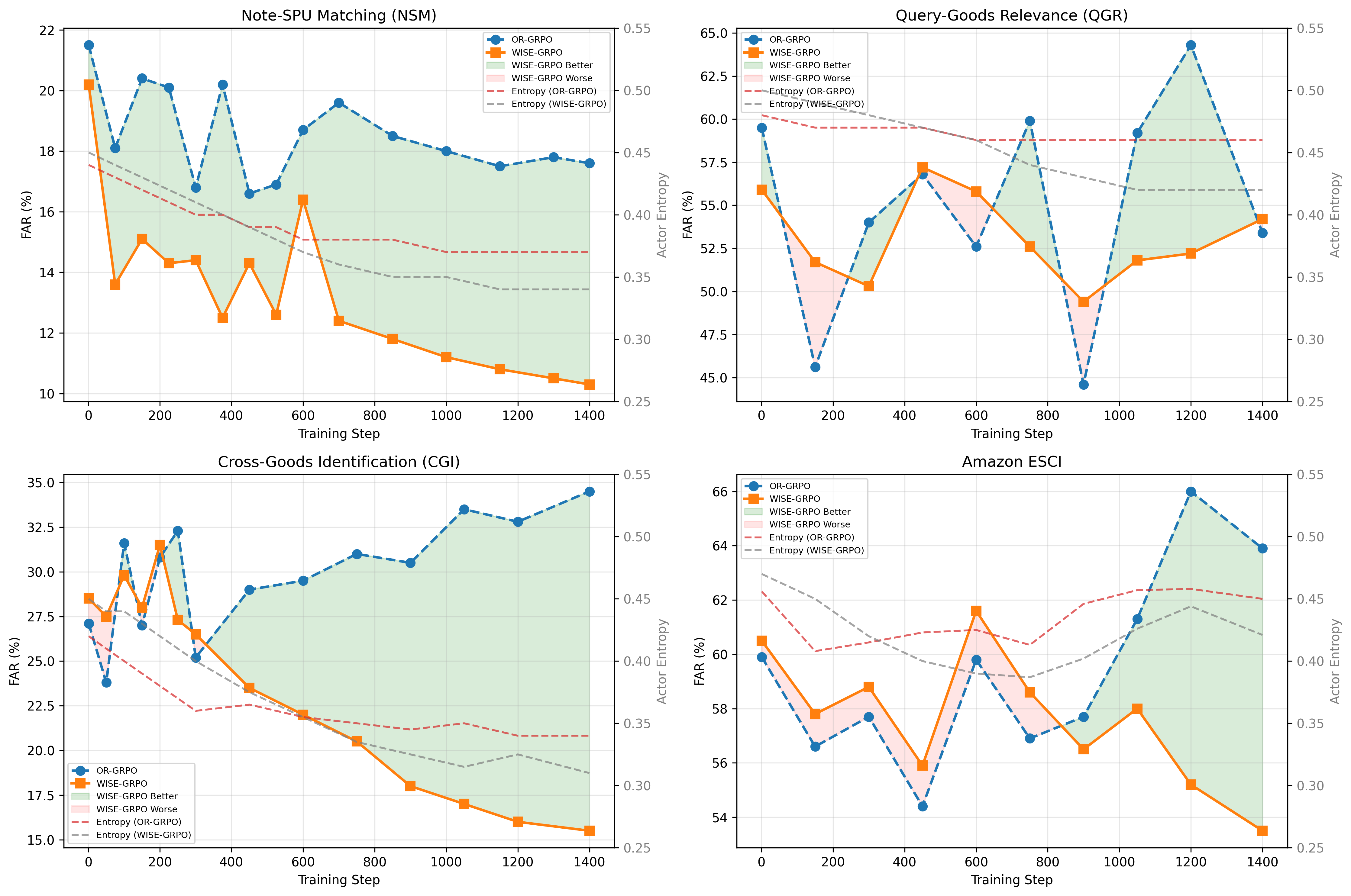}
 \centerline{\small (a) Evolution of Forced Association Rate (FAR)}
 \safeincludegraphics[width=0.95\linewidth]{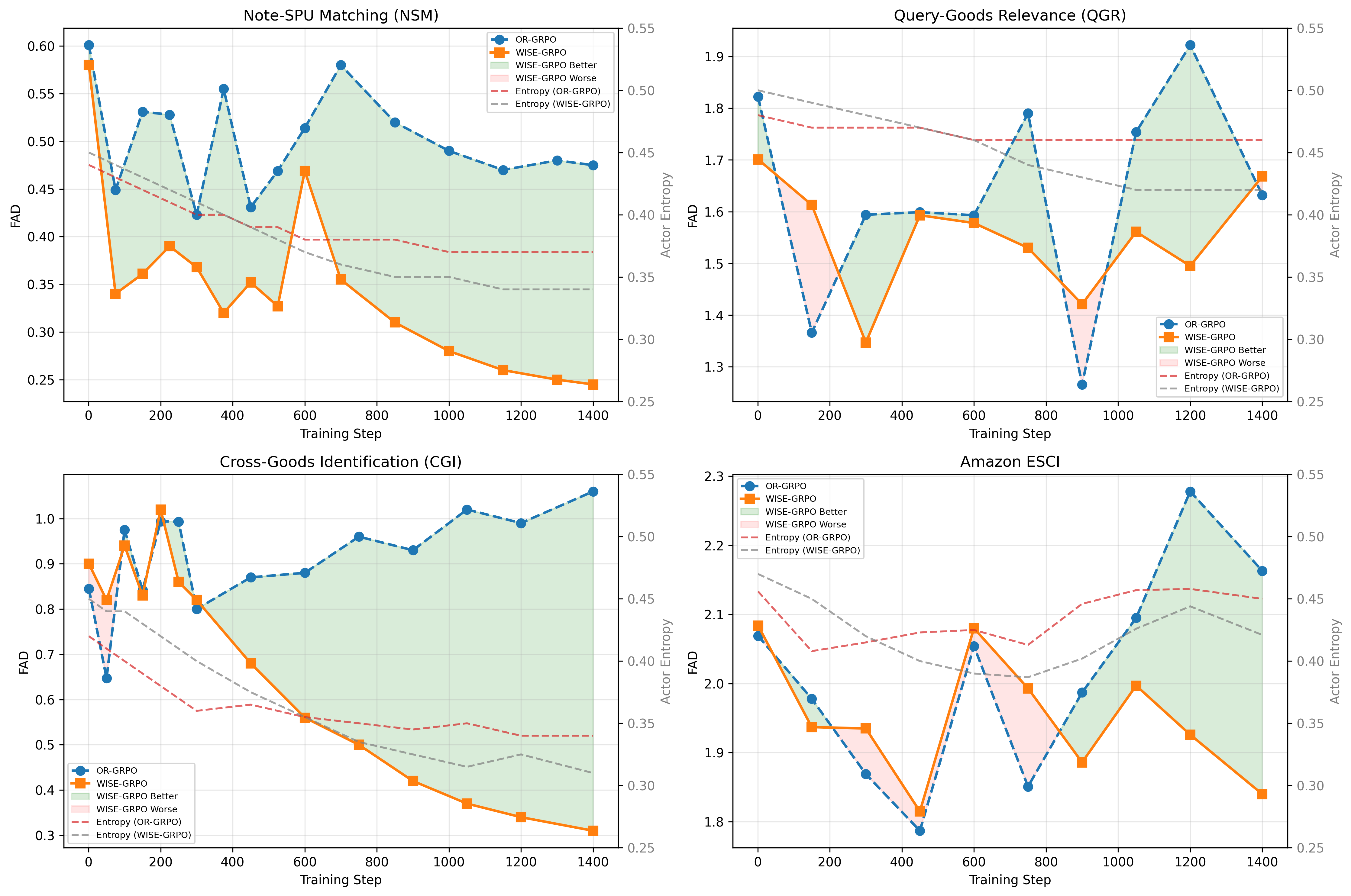}
 \centerline{\small (b) Evolution of Forced Association Density (FAD)}
 \caption{\textbf{WISE-GRPO drops forced associations and entropy together; the
 baseline drops entropy but keeps hallucinating.} FAR and FAD trajectories
 with policy entropy across four benchmarks.}
 \label{fig:appendix_forced_association}
\end{figure}

A decrease in policy entropy does not by itself imply the acquisition of
evidence-grounded reasoning. For the baseline, policy entropy smoothly
decreases, yet the forced-association rate rises to $64.3\%$ in the late stages
of the soft relevance judgment task, indicating that sparse binary rewards
drive the model to internalize pseudo-logic as a high-certainty strategy.

WISE-GRPO instead exhibits a phased alignment trajectory
(Figure~\ref{fig:appendix_forced_association}). In tasks with soft relevance
judgments, the model first probes legitimate decision boundaries, briefly
entering a high-entropy exploration phase where the forced-association rate
slightly exceeds the baseline. As Process Rewards accumulate, the model
completes logic internalization, leading to a simultaneous cliff-like drop in
both forced-association rate and policy entropy (an absolute reduction of
$12.1\%$ at checkpoint 1200). In strict binary matching tasks, forced
associations immediately trigger reasoning errors in the weak-evaluator
committee, so Process Rewards take effect without an exploration phase,
achieving suppression over the baseline throughout training with a relative
reduction of $36.7\%$.

\subsection{Qualitative case study}
\label{sec:appendix_case_study}

To concretize these dynamics, Table~\ref{tab:case_study} dissects a hard
sample that repeatedly triggered forced associations. The baseline answered
incorrectly $7$ times on this instance, whereas WISE-GRPO consistently
predicted correctly. Under the strict binary outcome-reward environment, the
baseline overfits superficial textual overlap and applies a compromising
concession clause in the final deduction. WISE-GRPO establishes a preemptive
negation logic, explicitly stating that the item does not match, is
inconsistent, and is not reflected—an uncompromising chain of evidence that
stably guides the committee to a correct negative judgment.

\begin{table}[t]
\caption{Case study comparing OR-GRPO and WISE-GRPO on a hard instance. The
baseline overfits textual overlap and hedges its final deduction; WISE-GRPO
issues an uncompromising negation chain.}
\label{tab:case_study}
\centering
\small
\renewcommand{\arraystretch}{1.35}
\begin{tabular}{p{0.20\linewidth} | p{0.72\linewidth}}
\toprule
\textbf{Input Context} &
 \textbf{Query:} Decorte water-emulsion perilla
 \textit{(Exact match intent)} \newline
 \textbf{Item:} Decorte perilla makeup primer isolation cream 3-in-1
 oil-control moisturizing, brand wwp, 40g \newline
 \textbf{Ground Truth:} Completely Irrelevant (Tier 0) \\
\midrule
\textbf{Baseline: OR-GRPO} \newline
Predict: Tier 2\quad\textcolor{red}{$\boldsymbol{\times}$} &
 \textbf{Step 1:} The query indicates the user wants a water-emulsion
 product with perilla ingredients\ldots \newline
 \textbf{Step 2:} The title mentions Decorte perilla isolation cream, brand
 wwp\ldots \newline
 \textbf{Step 3:} The brand Decorte partially matches the title; the product
 contains perilla\ldots isolation cream belongs to the primer category,
 which has some correlation\ldots \newline
 \textbf{Step 4:} \textbf{\textit{Although the brand name differs slightly,
 it can partially satisfy the user's needs overall.}} \ldots Therefore it
 is moderately relevant. \\
\midrule
\textbf{Ours: WISE-GRPO} \newline
Predict: Tier 0\quad\textcolor{green!60!black}{$\boldsymbol{\checkmark}$} &
 \textbf{Step 1:} The user is looking for Decorte brand perilla series
 products, a water-emulsion set\ldots \newline
 \textbf{Step 2:} The title is Decorte perilla isolation cream, brand
 wwp\ldots \newline
 \textbf{Step 3:} The product brand wwp \textbf{does not match} the Decorte
 in the query; the product is isolation cream while the user searches for
 a water-emulsion set, so the categories are \textbf{inconsistent};
 perilla-related descriptions are \textbf{not reflected} in the
 title\ldots \newline
 \textbf{Step 4:} The product \textbf{does not match in brand, category,
 and function}\ldots Completely irrelevant. \\
\bottomrule
\end{tabular}
\end{table}

\section{Dataset Details}
\label{sec:appendix_dataset}

The four benchmarks and one representative example per benchmark are shown in
Table~\ref{tab:dataset_overview}--\ref{tab:dataset_examples}. All take
multimodal (image + text) inputs. ESCI is a public benchmark released by
Amazon; QGR, NSM, and CGI are proprietary industrial datasets from a large
social-commerce platform.

\begin{table}[!t]
\caption{Overview of the four benchmarks.}
\label{tab:dataset_overview}
\centering
\small
\renewcommand{\arraystretch}{1.3}
\begin{tabular}{llll}
\toprule
\textbf{Benchmark} & \textbf{Type} & \textbf{Labels} & \textbf{Key Challenge} \\
\midrule
ESCI & Public, Amazon & E / S / C / I & Category and functional boundary \\
QGR & Proprietary & Tier 0--4 & Soft multi-level grading \\
NSM & Proprietary & Match / Non-match & Promotional intent recognition \\
CGI & Proprietary & Match / Non-match & Core entity attribute comparison \\
\bottomrule
\end{tabular}
\end{table}

\begin{table}[!t]
\caption{One representative example per benchmark, with images replaced by
textual descriptions.}
\label{tab:dataset_examples}
\centering
\small
\renewcommand{\arraystretch}{1.5}
\setlength{\tabcolsep}{8pt}
\begin{tabular}{@{} l p{0.70\linewidth} l @{}}
\toprule
\textbf{Benchmark} & \textbf{Input Fields} & \textbf{Label} \\
\midrule

ESCI
& \textbf{Query:} polka dot skirt \newline
 \textbf{Title:} Vfshow Womens Black and White Polka Dot Print Ruched Ruffle
 High Waist Pencil Midi Skirt \newline
 \textbf{Brand:} Vfshow \newline
 \textbf{Image:} one product image
& Exact \\
\cmidrule(lr){1-3}
QGR
& \textbf{Query:} yellow necklace \newline
 \textbf{Title:} CATHY JEWELRY Premium 5-Carat Rectangular Yellow Diamond
 Necklace \newline
 \textbf{Category:} Necklace \newline
 \textbf{Image:} one product image
& Tier 4 \\
\cmidrule(lr){1-3}
NSM
& \textbf{SPU:} Green Grape Pulp Drink, Local Life category \newline
 \textbf{SPU Image:} one beverage product image \newline
 \textbf{Note Title:} a summer tasting of green grape \newline
 \textbf{Note Body (excerpt):} a chilled Green Grape Pulp Drink became my cool
 companion in the park\ldots \newline
 \textbf{Note Image:} one note lifestyle image
& Match \\
\cmidrule(lr){1-3}
CGI
& \textbf{Product A:} Butterfly Star Cat Claw photocard, Collectible Cards
 category, one photocard image \newline
 \textbf{Product B:} Winter Karina photocard Cat Claw special edition,
 Collectible Cards category, one photocard image
& \mbox{Non-match} \\
\bottomrule
\end{tabular}
\end{table}

\section{Prompt Templates}
\label{sec:appendix_prompts}

This appendix provides the prompt templates used in the three
training stages described in Section~\ref{sec:rl_training}. All prompts were originally
written in Chinese and are presented here in English translation. The
three prompt types share identical user inputs and differ only in output
format: Section~\ref{sec:appendix_distill} uses answer-conditioned
distillation, Section~\ref{sec:appendix_policy} uses answer-first
Post-CoT, and Section~\ref{sec:appendix_committee} uses think-first
Pre-CoT.

\subsection{Oracle-Guided CoT Distillation Prompts}
\label{sec:appendix_distill}

The oracle receives the correct label and generates
a coherent four-step reasoning chain without mentioning the correct
label in Steps 1 through 3. We present the QGR prompt as
a representative example; for the other three tasks, only the label
definitions differ.

\begin{tcolorbox}[promptbox, title=System Prompt]
\textbf{Role:} Senior e-commerce relevance expert. \\[4pt]
\textbf{Task:} Given a query, a product, and the correct relevance tier, generate a coherent four-step reasoning process. Do not mention the correct tier in Steps 1 through 3. \\[4pt]
\textbf{Label Definitions:} \\
\hspace*{1em} Tier 4: Exact match across category, brand, and attributes. \\
\hspace*{1em} Tier 3: Highly relevant with minor discrepancies. \\
\hspace*{1em} Tier 2: Moderately relevant, partially satisfies the query. \\
\hspace*{1em} Tier 1: Marginally relevant, limited reference value. \\
\hspace*{1em} Tier 0: Irrelevant. \\[4pt]
\textbf{Output Format:} \\
\texttt{<think>} \\
Step 1: Identify query intent \\
Step 2: Extract key product attributes \\
Step 3: Assess relevance \\
Step 4: Derive the tier with justification \\
\texttt{</think>} \\
\texttt{[Tier label]}
\end{tcolorbox}

\begin{tcolorbox}[promptbox, title=User Prompt]
Query: \pvar{query} \\
Product Title: \pvar{title} \\
\texttt{[Task-specific fields]} \\[4pt]
The correct answer is [\pvar{correct\_label}]. \\
Justify in detail why this label applies.
\end{tcolorbox}

\subsection{Policy Model Prompts (Post-CoT)}
\label{sec:appendix_policy}

The policy model uses an answer-first Post-CoT format throughout both
the CoT SFT and GRPO stages, so the final prediction acts as an
upfront decision anchor.

\begin{tcolorbox}[promptbox, title=System Prompt]
You are an e-commerce domain expert. Generate your response in the following answer-first format: \\[4pt]
\texttt{<answer>} [label] \texttt{</answer>} \\
\texttt{<think>} [reasoning] \texttt{</think>} \\[4pt]
The \texttt{<think>} section should present your step-by-step analysis. The \texttt{<answer>} section should contain the concise final label.
\end{tcolorbox}

\begin{tcolorbox}[promptbox, title=User Prompt]
\raggedright

\textbf{[ESCI]} \\
\texttt{<image>} \\
Query: \pvar{query} \\
Title: \pvar{title} \quad Brand: \pvar{brand} \\
Assign one label: E (Exact) / S (Substitute) / C (Complement) / I (Irrelevant).
\tcbline

\textbf{[QGR]} \\
\texttt{<image>} \\
Query: \pvar{query} \\
Title: \pvar{title} \quad Category: \pvar{category} \\
SKU: \pvar{sku\_info} \\
Assign one tier: Tier 0 / 1 / 2 / 3 / 4.
\tcbline

\textbf{[NSM]} \\
SPU Image: \texttt{<image>} \quad SPU: \pvar{spu\_name} \quad Category: \pvar{spu\_category} \\
Note Image: \texttt{<image>} \quad Note Title: \pvar{note\_title} \\
Note Body: \pvar{note\_body} \\
Output Match or Non-match.
\tcbline

\textbf{[CGI]} \\
Product A: \texttt{<image>} \quad Title: \pvar{title\_A} \\
Brand: \pvar{brand\_A} \quad Category: \pvar{category\_A} \\
Product B: \texttt{<image>} \quad Title: \pvar{title\_B} \\
Brand: \pvar{brand\_B} \quad Category: \pvar{category\_B} \\
Output Match or Non-match.
\end{tcolorbox}

\subsection{Weak-Model Committee Prompts (Pre-CoT)}
\label{sec:appendix_committee}

The committee shares the same user prompts as the policy
model. The only difference is the system prompt, which enforces
a think-first output format.

\begin{tcolorbox}[promptbox, title={System Prompt}]
You are an e-commerce domain expert. Generate your response in the following think-first format: \\[4pt]
\texttt{<think>} [reasoning] \texttt{</think>} \\
\texttt{<answer>} [label] \texttt{</answer>} \\[4pt]
The \texttt{<think>} section should present your step-by-step analysis. The \texttt{<answer>} section should contain the concise final label.
\end{tcolorbox}

During GRPO training, for each step $k$ the policy reasoning trace is
truncated and sent to the committee as a prefix-continuation prompt:

\begin{tcolorbox}[promptbox, title=Prefix-Continuation Format (Step $k$)]
\texttt{[user prompt]} \\
\texttt{<think>} \\
Step 1: \pvar{$s_1$} \\
... \\
Step k: \pvar{$s_k$} \\[4pt]
\textit{Truncated here. The closing \texttt{</think>} and \texttt{<answer>} tags are withheld, forcing the committee to independently resume reasoning and produce a label.}
\end{tcolorbox}

\section{Training and Inference Details}
\label{sec:appendix_details}

We use DeepSpeed ZeRO-Stage 2 with FlashAttention-2 and bfloat16 mixed-precision for all training stages. For SFT and reward-model (RM) training, the learning rate is $1\times10^{-5}$ with a cosine scheduler and a warmup ratio of 0.1. We train for 2 epochs with a global batch size of 64, using the Liger kernel for efficiency.

For the RL stage (WISE-GRPO), we use vLLM for trajectory rollout, allocating 70\% of GPU memory (\texttt{gpu\_memory\_utilization=0.7}) to the inference engine. The learning rate is $2\times10^{-6}$ with a global batch size of 64, a per-device batch size of 2, and gradient accumulation of 4. The rollout top-$p$ is 1.0 and the group size $G$ is 8. WISE-GRPO takes about $3.7\times$ the wall-clock training time of OR-GRPO (113.5h vs.\ 30.6h) and about $1.2\times$ that of MR-GRPO; since committee members are queried concurrently, the overhead is dominated by the sequential per-step verification rather than committee size.

\begin{table}[htbp]
\centering
\small
\caption{Detailed hyperparameters used in our experiments.}
\label{tab:hyperparameters}
\begin{tabular}{llc}
\toprule
\textbf{Stage} & \textbf{Hyperparameter} & \textbf{Value} \\
\midrule
\multirow{7}{*}{SFT \& RM}
& Learning rate & $1\times10^{-5}$ \\
& LR scheduler & Cosine \\
& Warmup ratio & 0.1 \\
& Global batch size & 64 \\
& Gradient accumulation steps & 2 \\
& Training epochs & 2 \\
& Cutoff length (tokens) & 16{,}384 \\
\midrule
\multirow{10}{*}{RL (WISE-GRPO)}
& Learning rate & $2\times10^{-6}$ \\
& Global batch size & 64 \\
& Per-device batch size & 2 \\
& Gradient accumulation steps & 4 \\
& Training epochs & 1 \\
& Max prompt length (tokens) & 8{,}192 \\
& Max response length (tokens) & 4{,}096 \\
& vLLM GPU utilization & 0.7 \\
& Rollout top-$p$ & 1.0 \\
& Rollout group size $G$ & 8 \\
\bottomrule
\end{tabular}
\end{table}

\end{document}